%% file: bmvc_final.tex
\documentclass{bmvc2k}
\usepackage[normalem]{ulem}
\usepackage{booktabs}
\usepackage{multirow}
\usepackage{algorithm}
\usepackage{algorithmic}
\usepackage{amsmath}
\usepackage{amssymb}
\usepackage{bm}         %
\usepackage{booktabs}   %
\usepackage{setspace}
\title{\uline{M}otion-\uline{E}quivariant \uline{P}seudo-\uline{V}ideo \uline{A}ugmentation: Video-Style Generalization from a Single Static Polyp Dataset}

\addauthor{Zhuoyu Wu$^{\dagger}$}{zhuoyu.wu@monash.edu}{1}
\addauthor{Wenhui Ou}{wouab@connect.ust.hk}{3}  
\addauthor{Qinchen Wu}{qinchen.wu62@gmail.com}{4}
\addauthor{Mingze Sun}{mingze.sun@monash.edu}{1}
\addauthor{Pei-Sze Tan}{tpeisze@nii.ac.jp}{5}
\addauthor{Wenqi Fang}{wq.fang@siat.ac.cn}{2}
\addauthor{Rapha\"{e}l C.-W. Phan}{raphael.phan@monash.edu}{1}

\addinstitution{
CyPhi ($\Psi\Phi$) AI Lab, Monash University, Malaysia campus
}
\addinstitution{
Shenzhen Institute of Advanced Technology, Chinese Academy of Sciences, P.R.China
}
\addinstitution{
Department of Electronic \& Computer  
Engineering, Hong Kong University
of Science \& Technology, P.R.China
}
\addinstitution{
College of Design and Engineering, National University of Singapore, Singapore
}
\addinstitution{
National Institute of Informatics, Japan
}

\runninghead{Student, Prof, Collaborator}{BMVC Author Guidelines}

\begin{document}

\maketitle
\begingroup
\renewcommand{\thefootnote}{\fnsymbol{footnote}}
\footnotetext[2]{Corresponding author.}
\endgroup

\vspace{-3mm}

\begin{abstract}
Endoscopic polyp segmentation models are commonly trained as still-image segmenters, yet their clinical deployment faces video-style failures caused by camera displacement, motion blur, transient defocus, and quality fluctuation. Static augmentation can diversify appearances, but it still treats each manual mask as an isolated supervision event. We propose \textbf{MEPVA}, a motion-cued pseudo-video augmentation framework that turns one static image–mask pair into a short mask-consistent episode with controlled inter-frame displacement and motion-coupled degradation. Because the dominant displacement is known from the generator, the model can be trained with an explicit mask-propagation objective rather than relying on noisy estimated flow or real video annotation. The learned model remains an ordinary single-frame segmenter at test time, adding no parameters, temporal memory, optical-flow module, or multi-frame inference cost. Trained only on Kvasir-SEG and evaluated zero-shot on external polyp benchmarks, \textbf{MEPVA} improves degraded-set Dice from 0.652 with AugMix to 0.725 under three-seed SegFormer-B0 experiments, with consistent gains across multiple backbones. Under data scarcity, \textbf{MEPVA} remains effective with only 12.5\% of the training images, supporting the view that pseudo-video episodes amortize scarce static annotations into richer motion-structured supervision. Ablations show that episode generation is the main source of robustness, while correct displacement cues provide targeted benefit on video-derived evaluation and expose a trade-off between context invariance and temporal consistency in augmentation design. The code and implementation details are available at: \url{https://github.com/ReaganWu/MEPVA}.
\end{abstract}

\input{section/Sec_I_Intro}

\input{section/Sec_II_Related_Work}
\input{section/Sec_III_Method}

\input{section/Sec_IV_Experiments}

\input{section/Sec_V_Discussion}
\input{section/Sec_VI_Conclusion}

\bibliography{egbib}
\end{document}

%% file: section/Sec_I_Intro.tex
\begin{figure}
    \centering
    \includegraphics[width=0.95\linewidth]{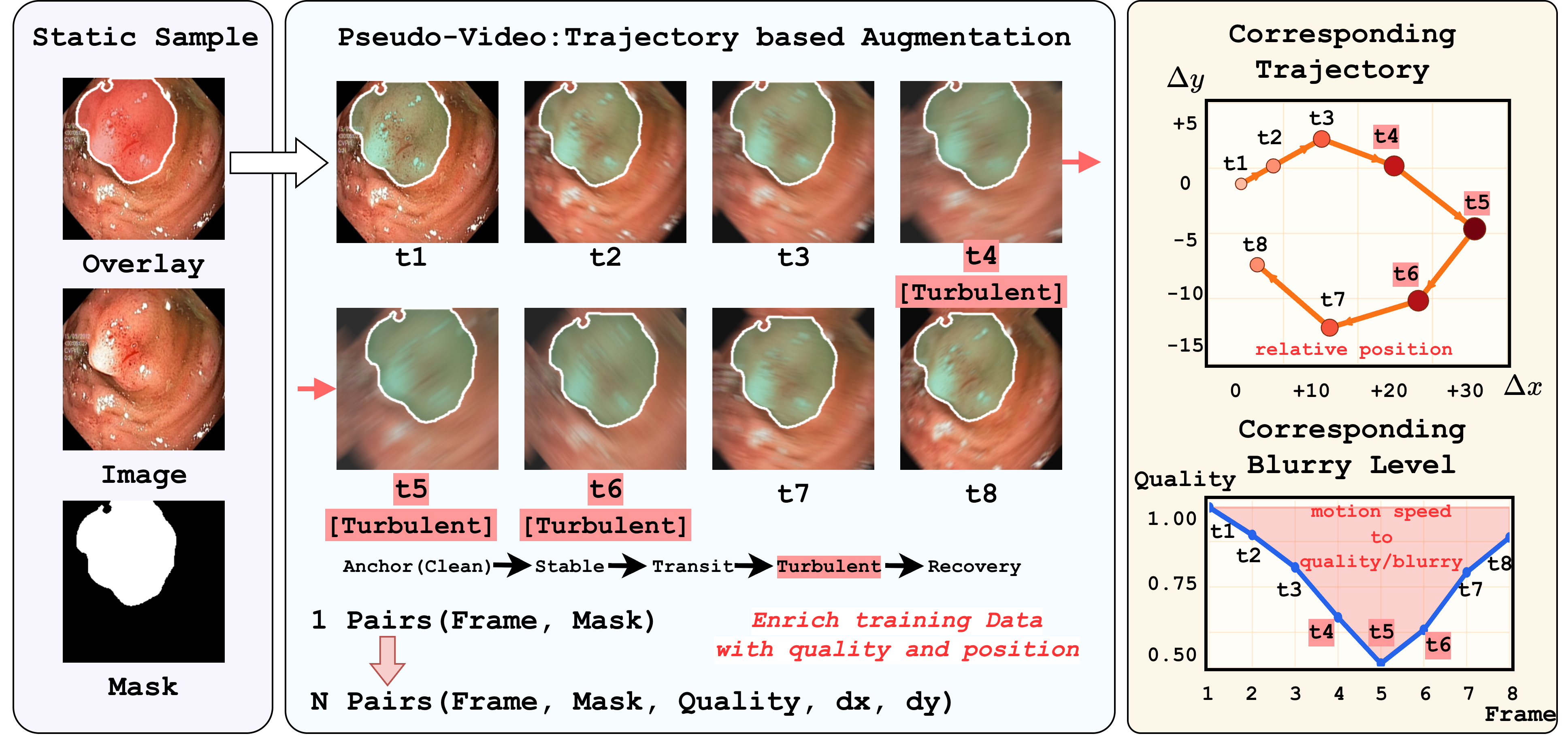}
    \caption{Conceptual illustration of Motion-Equivariant Pseudo-Video Augmentation (MEPVA).
    Starting from a single static polyp image--mask pair, MEPVA renders a short pseudo-video episode by applying camera-like local field-of-view displacement and motion-coupled quality degradation.
    Because the generator controls the relative displacement between adjacent frames, each pseudo-video episode provides both frame-wise mask annotations and known motion cues for training.
    The trajectory and quality plots visualize how the synthetic episode evolves through stable, transition, turbulent, and recovery phases.
    This converts static supervision into temporally structured training data while preserving single-frame inference at test time.
    }
    \label{fig:placeholder}
\end{figure}

\section{Introduction}
\label{sec:introduction}

Colonoscopy is inherently a video acquisition process, yet most polyp segmentation models are trained and evaluated as still-image segmenters. A single annotated frame is treated as an independent image--mask pair, and robustness is usually pursued by designing stronger architectures or applying stronger static data augmentation. This formulation has led to substantial progress on standard polyp segmentation benchmarks, where encoder--decoder networks, attention-based models, and transformer-hybrid architectures can produce accurate masks on clean images~\cite{2015unet,fan2020pranet,zhang2020adaptive,wei2021shallow,zhang2021transfuse}. However, the formulation also hides a mismatch between the training signal and the acquisition process: during real colonoscopy, the apparent polyp region changes under camera motion, unstable local field of view, defocus, motion blur, illumination changes, and partial boundary degradation. A model that performs well on isolated clean frames may therefore still fail under video-style distribution shift.

A common response is to enlarge the static augmentation space. Methods such as Cutout, MixUp, CutMix, AugMix, Copy-Paste, and other mask-aware mixing strategies perturb appearance, occlusion, local texture, or object composition~\cite{cutout,mixup,cutmix,augmix,copypaste}. These techniques are valuable and often strong, but they remain frame-wise: each augmented sample is supervised as an independent image. They do not explicitly ask the model to produce masks that move consistently with the visual content across adjacent frames. In colonoscopy, this missing temporal constraint is not a minor detail. Motion blur, unstable framing, and boundary disappearance are often consequences of acquisition dynamics rather than purely static appearance variation. This suggests a different question: can we inject a temporal inductive bias into a still-image segmentation model without requiring real video annotations or changing the test-time inference protocol?

This paper answers the question with \emph{Motion-Equivariant Pseudo-Video Augmentation} (MEPVA). Starting from a standard static image--mask pair, MEPVA generates a short pseudo-video episode by simulating local camera displacement, field-of-view changes, and motion-coupled degradations. Because the generator controls the dominant displacement between consecutive frames, the resulting episode provides a known motion cue. We use this cue to impose a supervised mask-tracking loss: the prediction from one frame should, after being warped according to the known displacement, agrees with the rendered annotation in the next frame. Unlike prediction-to-prediction temporal consistency, this objective is anchored by ground-truth masks. Unlike video segmentation methods, it does not introduce temporal memory, optical-flow estimation, recurrent inference, or multi-frame input at test time. The trained model remains an ordinary single-frame segmenter.

The key idea is not to claim that synthetic translation fully models colonoscopy
dynamics. It does not: real endoscopic videos contain non-rigid tissue
deformation, specular highlights, fluid motion, abrupt camera rotation, and
instrument occlusion. Instead, MEPVA uses a simple and controlled motion cue as
a supervisory device. The role of pseudo-video is to transform static annotations
into temporally structured supervision: the image may be degraded and displaced,
but the mask should remain geometrically consistent with the induced motion.
Thus, MEPVA targets video-style robustness by enforcing motion-equivariant mask
behaviour during training, while preserving the standard single-frame inference
protocol.

Empirically, MEPVA improves the robustness profile of still-image segmenters
under video-derived and degraded evaluation. Under the default SegFormer-B0
configuration, three-seed experiments show that MEPVA improves Avg8 from
$0.709\pm0.004$ with AugMix to $0.747\pm0.003$, and Blur from
$0.652\pm0.010$ to $0.725\pm0.007$. Diagnostic ablations further show that
pseudo-video episode generation provides the main robustness signal, while
known-motion tracking gives a targeted benefit for ETIS-style video-derived
generalization. Cross-backbone and reduced-data experiments indicate that the
effect is not tied to a specific architecture or full-data setting.

Our contributions are summarized as follows:
\begin{itemize}
\item We propose MEPVA, a training-time pseudo-video augmentation framework that
turns static polyp image--mask pairs into short motion-coupled episodes, while
retaining standard single-frame inference without architectural modification.

\item We introduce a known-motion mask-tracking objective that uses the
generator-provided global translation between adjacent pseudo-frames to impose
weak motion-equivariance supervision, without requiring real video annotations,
optical-flow estimation, temporal memory, or multi-frame inference.

\item We conduct a broad robustness analysis across degraded evaluation,
video-derived out-of-domain testing, cross-backbone transfer, reduced-data training, and diagnostic ablations. The results show that pseudo-video
augmentation improves video-style robustness and is complementary to
context-oriented static augmentation.
\end{itemize}

%% file: section/Sec_II_Related_Work.tex
\section{Related Work}
\label{sec:related_work}

\subsection{Polyp Segmentation and Domain Generalization}
\label{sec:rw_polyp_dg}

Automatic polyp segmentation is a central task in computer-aided colonoscopy. U-Net~\cite{2015unet} established the standard encoder--decoder formulation for dense medical image segmentation with paired image--mask supervision. Later polyp-specific models mainly improve architectural design, for example by refining uncertain boundaries, aggregating multi-scale context, or combining convolutional and transformer features. Representative methods include PraNet~\cite{fan2020pranet}, ACSNet~\cite{zhang2020adaptive}, SANet~\cite{wei2021shallow}, and TransFuse~\cite{zhang2021transfuse}.

Despite these advances, robust generalization remains difficult because colonoscopy data vary across centers, devices, operators, imaging conditions, and patient populations. Public benchmarks such as Kvasir-SEG~\cite{kvasir-dataset}, CVC-ClinicDB~\cite{clinicdb-dataset}, ColonDB~\cite{colondb-dataset}, ETIS-Larib~\cite{etis-dataset}, and PolypGen~\cite{polypgen-dataset} exhibit substantial shifts in appearance, scale, boundary visibility, and acquisition artifacts. Rather than proposing another segmentation backbone, MEPVA improves the training signal for existing still-image segmenters by injecting pseudo-temporal supervision while preserving the same single-frame inference protocol.

\subsection{Static Data Augmentation for Segmentation}
\label{sec:rw_static_aug}

Data augmentation is widely used to improve generalization under limited annotation and domain shift. Classical spatial and photometric transformations perturb image appearance while preserving labels, while stronger regularizers such as Cutout~\cite{cutout}, MixUp~\cite{mixup}, CutMix~\cite{cutmix}, and AugMix~\cite{augmix} improve robustness through masking, interpolation, patch mixing, or stochastic augmentation chains. For segmentation, mask-aware strategies are especially relevant: Copy-Paste~\cite{copypaste} pastes annotated objects into new contexts, and Keepmix~\cite{keepmix} shows that label-preserving cross-domain mixing can benefit semantic segmentation.

These methods are effective but remain frame-wise: each augmented sample is supervised as an isolated image. They primarily address appearance variation, occlusion, texture perturbation, and context recomposition, but do not explicitly supervise how masks should behave under acquisition-induced displacement, unstable field of view, defocus, or motion blur. MEPVA is complementary to this line of work. It converts a still image--mask pair into a short pseudo-video episode and uses the generator-controlled displacement to provide temporally structured mask supervision.

\subsection{Temporal and Equivariant Supervision}
\label{sec:rw_temporal_equivariance}

Temporal information has been extensively studied in video recognition and segmentation. Efficient video semantic segmentation methods such as Deep Feature Flow~\cite{deepfeatureflow} and Accel~\cite{accel} propagate or correct features across frames, often using optical flow or keyframe mechanisms. Semi-supervised video object segmentation methods such as STM~\cite{stm} and STCN~\cite{stcn} model dense space--time correspondences through memory or matching, while self-supervised temporal correspondence methods enforce cycle consistency across time~\cite{cycletime}. These approaches demonstrate the value of temporal cues, but they generally assume real video input, temporal memory, optical flow, or multi-frame inference.

MEPVA differs in both setting and objective. It uses pseudo-video only during
training to transfer a temporal inductive bias to a still-image segmenter,
without requiring real video annotations or multi-frame inference at test time.
This is related to equivariance learning, where predictions are encouraged to
transform consistently with inputs under known transformations~\cite{gcnn}.
MEPVA instantiates a motion-specific form of equivariance: the previous
prediction is warped according to the known pseudo-camera displacement and
supervised against the rendered annotation in the next frame, distinguishing it
from static transformation consistency and unsupervised temporal consistency.

%% file: section/Sec_III_Method.tex
\begin{figure}[!b]
    \centering
    \includegraphics[width=0.95\linewidth]{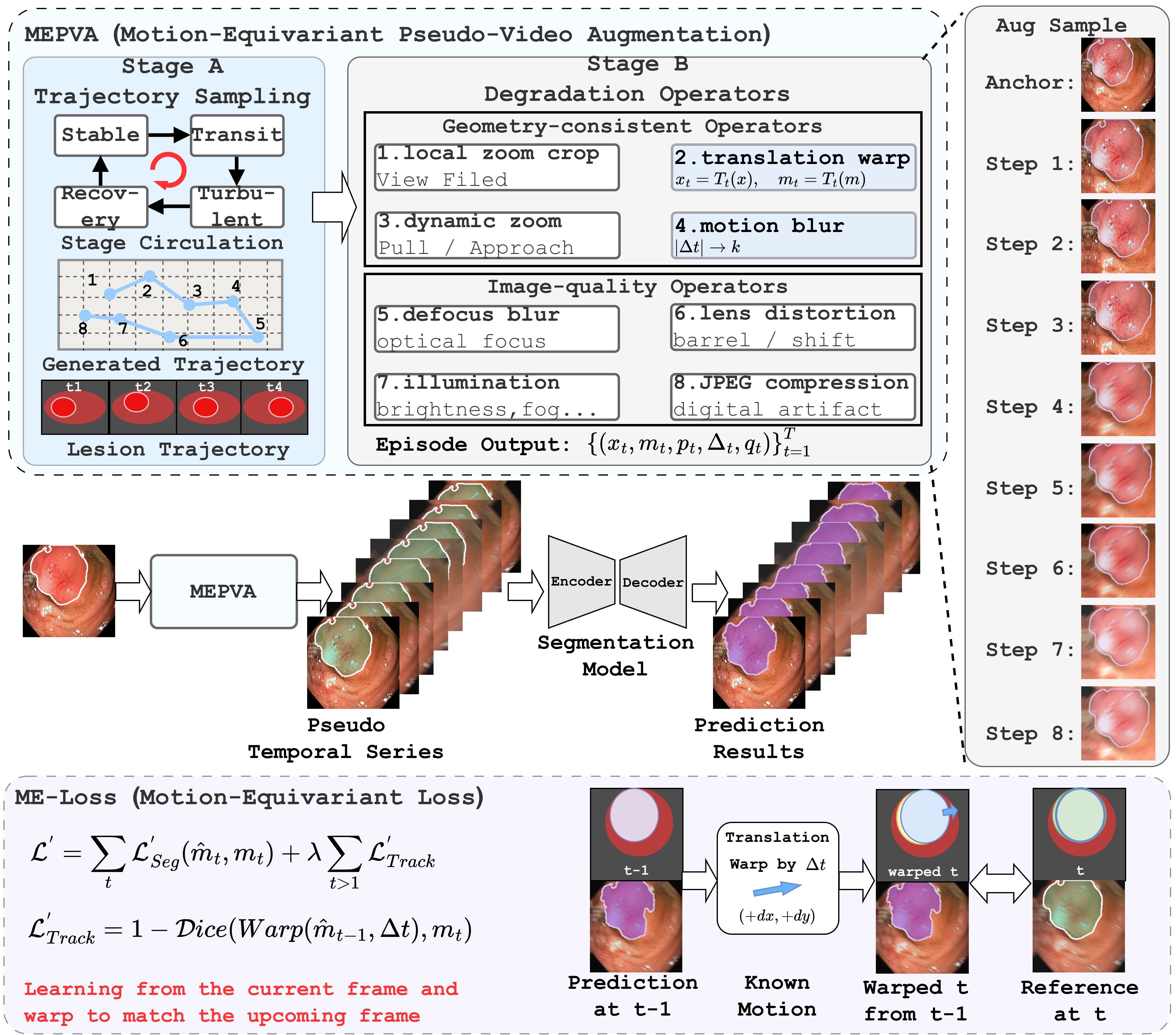}
    \caption{
    Overview of MEPVA. Given a static image--mask pair, MEPVA samples a camera-like trajectory and renders a short pseudo-video episode with mask-consistent geometry and motion-coupled degradation. Each generated frame receives ordinary segmentation supervision. For adjacent frames, the previous prediction is warped by the generator-provided dominant displacement and supervised against the current rendered annotation. The pseudo-video generator and tracking loss are used only during training; inference remains standard single-frame segmentation.
    }
    \label{fig:mepva_overview}
\end{figure}

\section{Method}
\label{sec:method}

\subsection{Overview}
\label{sec:method_overview}

Conventional augmentation for polyp segmentation converts each annotated image
into independent image--mask pairs.  Such training exposes the segmenter to
appearance and geometric variation, but it does not provide an explicit
supervisory signal for the inter-frame camera motion, transient blur, and
quality fluctuation that occur in colonoscopy video.  We address this mismatch
with \textbf{MEPVA} (\textit{Motion-Equivariant Pseudo-Video Augmentation}), a
training-only framework that converts a static annotated image into a short
mask-consistent pseudo-video episode and supervises a single-frame segmenter
with both per-frame segmentation and known-motion mask tracking.

Let $\mathcal{D}=\{(\mathbf{x}_i,\mathbf{m}_i)\}_{i=1}^{N}$ denote the static
training set, where $\mathbf{x}_i\in\mathbb{R}^{H\times W\times 3}$ is an RGB
image and $\mathbf{m}_i\in\{0,1\}^{H\times W}$ is the binary lesion mask.  The
MEPVA generator $\mathcal{G}$ maps each pair to an ordered $T$-frame episode,
\begin{equation}
  \mathcal{G}(\mathbf{x}_i,\mathbf{m}_i)
  =
  \bigl\{
    (\mathbf{x}_{i,t},\mathbf{m}_{i,t},
     \boldsymbol{\Delta}_{i,t},q_{i,t})
  \bigr\}_{t=1}^{T},
  \label{eq:episode}
\end{equation}
where $\mathbf{x}_{i,t}$ is the rendered pseudo-frame, $\mathbf{m}_{i,t}$ is
the corresponding transformed mask, and
$\boldsymbol{\Delta}_{i,t}=(\Delta x_{i,t},\Delta y_{i,t})\in\mathbb{R}^2$
is the known global translation displacement between adjacent frames derived
from the sampled synthetic trajectory.
A standard frame-wise segmenter $f_\theta$ is applied independently to each
generated frame,
\begin{equation}
  \hat{\mathbf{m}}_{i,t}=f_\theta(\mathbf{x}_{i,t}).
\end{equation}
MEPVA therefore does not introduce a video model.  The temporal structure is
used only during training to define an additional mask-tracking objective.  At
test time, the generator and tracking loss are discarded, and the trained model
receives a single image exactly as a standard segmentation baseline does.

\subsection{Pseudo-Video Episode Generation}
\label{sec:pseudo_video_generation}

\subsubsection{Local field-of-view and trajectory sampling}
\label{sec:trajectory_sampling}

Before episode generation, the source image--mask pair is resized to the
network input resolution and receives the same base geometric augmentation as
the single-frame baseline.  The generator may then sample a lesion-centred
local field-of-view crop and resize it back to the input resolution.  This crop
preserves lesion context while providing sufficient spatial margin for
camera-like motion, avoiding the degenerate case where large translations move
the foreground outside the image and create mostly padded frames.

Each episode starts from an anchor frame at $t=1$.  For the remaining frames,
we sample a Markov state sequence over
\[
\mathcal{S}=\{\textit{stable},\textit{transit},
\textit{turbulent},\textit{recovery}\},
\]
where the four states correspond to small motion, moderate transition, strong
motion with quality degradation, and recovery, respectively. This process is
not learned or intended as a faithful model of colonoscopy dynamics. It is a
fixed motion curriculum calibrated to coarse PolypGen continuity targets, such as short runs, mostly small-to-moderate displacements, occasional abrupt motion,
and recovery. The transition probabilities are manually specified rather than estimated from transition counts. Rows denote the current state, columns denote the next state, and the resulting row-stochastic matrix is
\begin{equation}
  \mathbf{P}=
  \begin{pmatrix}
    0.44 & 0.30 & 0.10 & 0.16 \\
    0.22 & 0.32 & 0.26 & 0.20 \\
    0.12 & 0.26 & 0.32 & 0.30 \\
    0.54 & 0.24 & 0.08 & 0.14
  \end{pmatrix},
  \label{eq:markov}
\end{equation}

Each entry $P_{ab}$ denotes the probability of transitioning from current state
$a$ to next state $b$ under the state order above.
with initial probabilities $[0.58,0.20,0.05,0.17]$. Given state $s_{i,t}$, we
first sample a motion scale $\sigma_{i,t}$ from a state-dependent uniform range and
then draw a 2D motion step
$\boldsymbol{\epsilon}_{i,t}\sim\mathcal{N}(\mathbf{0},\sigma_{i,t}^2\mathbf{I})$.
The scale ranges are $[1.5,2.3]$ px for \textit{stable}, $[8.0,11.5]$ px for
\textit{transit}, $[24.0,34.0]$ px for \textit{turbulent}, and $[2.8,4.2]$ px
for \textit{recovery}.
The camera position evolves as
\begin{equation}
  \mathbf{p}_{i,t} = \mathbf{p}_{i,t-1} + \boldsymbol{\epsilon}_{i,t}
- \alpha \mathbf{p}_{i,t-1}
  \quad \alpha=0.055, \quad \mathbf{p}_1=\mathbf{0}.
  \label{eq:trajectory}
\end{equation}

The centre-pull term prevents unbounded drift and allows recovery after large
motion.  The adjacent-frame displacement used for tracking supervision is the known
global translation between two consecutive synthetic trajectory positions:
\begin{equation}
  \boldsymbol{\Delta}_{i,t}
    =
    (\Delta x_{i,t},\Delta y_{i,t})
    =
    \mathbf{p}_{i,t}-\mathbf{p}_{i,t-1},
    \qquad t>1.
  \label{eq:delta}
\end{equation}
while the anchor frame has no predecessor and is excluded from the tracking
term.

\subsubsection{Motion-coupled degradation operators}
\label{sec:degradation_operators}

The sampled trajectory controls not only frame geometry but also the severity
of several video-like degradations.  In particular, the inter-frame speed
\begin{equation}
  v_{i,t}=\lVert p_{i,t}-p_{i,t-1}\rVert_2
  \label{eq:speed}
\end{equation}
determines directional motion blur: blur is applied only when the displacement
is non-trivial, and its kernel size increases with $v_{i,t}$ up to a fixed
cap.  This prevents blur from being an independent image corruption and ties it
to the same camera motion that defines the tracking supervision.

The generator additionally applies optical, illumination, visibility, and
compression perturbations, including mild defocus, optical distortion,
brightness/contrast jitter, haze, specular-like highlights, and JPEG
compression.  The first frame is not always pristine: its anchor quality is
sampled from pristine, light, and moderate degradation levels.  This design
discourages the model from using temporal index as a shortcut for frame
quality.

\subsubsection{Mask-consistent rendering}
\label{sec:mask_consistent_rendering}

All operations that alter spatial geometry are applied consistently to the
image and the binary mask.  Translation and local affine transforms use
nearest-neighbour interpolation for masks, and optical distortion uses the same
spatial remapping for both image and mask.  Photometric operations, including
blur, illumination changes, fog, highlights, and compression, are applied only
to the image.  The generator also allows mild centre-preserving rotation/scale
jitter and small boundary-level mask morphology for non-anchor frames, which
approximates frame-to-frame changes in lesion visibility while preserving the
same foreground identity.

This distinction is important for the supervision used below.  MEPVA does not
assume that the rendered pseudo-video admits exact dense optical flow under
pure translation.  Instead, $\boldsymbol{\Delta}_{i,t}$ is treated as a known
dominant camera-displacement cue that is reliable enough for mask-level
tracking supervision.

The quality score $q_{i,t}$ in Eq.~\eqref{eq:episode} is used only as metadata
for generator diagnostics.  It is not predicted by the model and is not part of
the main training objective.

\subsection{Motion-Equivariance Supervision}
\label{sec:motion_equivariance_supervision}

\subsubsection{Equivariance formulation}
\label{sec:equivariance_formulation}

For a geometric transformation $\mathcal{T}$, an ideal segmenter should satisfy
the equivariance relation
\begin{equation}
  f_\theta(\mathcal{T}(\mathbf{x}))
  \approx
  \mathcal{T}(f_\theta(\mathbf{x})).
  \label{eq:equivariance_general}
\end{equation}
In real colonoscopy videos, enforcing this relation directly is difficult
because dense inter-frame correspondence is unknown and optical-flow estimates
can be unreliable around blur, specular highlights, and deformable tissue.
Unlike video methods that estimate dense optical flow~\cite{pwcnet, raft},
MEPVA uses the generator-controlled global translation between adjacent
pseudo-frames as a supervised cue. This cue is weaker than exact pixel-wise
correspondence, but it is controlled, annotation-preserving, and available for
every generated adjacent-frame pair.

\subsubsection{Known-motion mask-tracking loss}
\label{sec:mask_tracking_loss}

For each valid adjacent pair $(t-1,t)$, the previous probability mask is warped
by the known displacement:
\begin{equation}
  \widetilde{\mathbf{m}}_{i,t-1\rightarrow t}
  =
  \mathcal{W}
  \bigl(
    \hat{\mathbf{m}}_{i,t-1};
    \boldsymbol{\Delta}_{i,t}
  \bigr),
  \label{eq:warp}
\end{equation}
where $\boldsymbol{\Delta}{i,t}=(\Delta x{i,t},\Delta y_{i,t})$ is obtained from
the difference between two consecutive synthetic trajectory positions, and
$\mathcal{W}(\cdot;\boldsymbol{\Delta})$ denotes differentiable bilinear
warping with zero padding, implemented in the spirit of spatial transformer
sampling~\cite{spatial-transformer}. This warp corresponds to a generator-known
global translation, rather than a dense optical-flow field.

\begin{equation}
  \mathcal{L}_{\mathrm{track}}
  =
  \frac{1}{|\mathcal{P}|}
  \sum_{(i,t)\in\mathcal{P}}
  \left[
    1-\mathrm{Dice}
    \left(
      \mathcal{W}(\hat{\mathbf{m}}_{i,t-1};
      \boldsymbol{\Delta}_{i,t}),
      \mathbf{m}_{i,t}
    \right)
  \right],
  \label{eq:ltrack}
\end{equation}
where $\mathcal{P}$ indexes valid adjacent-frame links, excluding anchor frames
without predecessors. This is not a prediction-to-prediction consistency
regulariser. The current-frame target is the generated annotation
$\mathbf{m}_{i,t}$, so the loss remains grounded in the transformed manual mask
rather than in the model's own current prediction.

Since the pseudo-video generator may include mild non-translational effects,
$\boldsymbol{\Delta}_{i,t}$ is not intended to reconstruct exact dense mask
motion. Instead, the tracking term serves as a weak auxiliary constraint that
encourages predictions to remain compatible with the dominant camera-induced
translation, while the per-frame segmentation loss remains the primary source
of pixel-level supervision.

\subsubsection{Training objective and inference protocol}
\label{sec:training_objective}

All generated frames also receive ordinary segmentation supervision,
\begin{equation}
  \mathcal{L}_{\mathrm{seg}}
  =
  \frac{1}{|\Omega|}
  \sum_{(i,t)\in\Omega}
  \left[
    1-\mathrm{Dice}
    \left(
      \hat{\mathbf{m}}_{i,t},
      \mathbf{m}_{i,t}
    \right)
  \right],
  \label{eq:lseg}
\end{equation}
where $\Omega$ denotes the set of generated frames used for segmentation
training.  The final objective is
\begin{equation}
  \mathcal{L}
  =
  \mathcal{L}_{\mathrm{seg}}
  +
  \lambda_{\mathrm{track}}\mathcal{L}_{\mathrm{track}}.
  \label{eq:total}
\end{equation}
The episode length and tracking weight are experiment-level hyperparameters;
we keep them symbolic here and instantiate them in the experimental setup.

At inference time, MEPVA is removed entirely.  The deployed model uses no
pseudo-video generator, temporal input, memory module, motion estimator, or
tracking loss.  Consequently, MEPVA changes the training signal but not the
inference architecture, parameter count, or single-image latency.

\begin{algorithm}[t]
\caption{MEPVA training iteration}
\label{alg:mepva}
\small
\begin{algorithmic}[1]
\REQUIRE Static image--mask pairs, segmenter $f_\theta$, episode length $T$
\FOR{each mini-batch}
  \STATE Generate pseudo-video episodes using Eqs.~\eqref{eq:markov}--\eqref{eq:delta}
  \STATE Render mask-consistent pseudo-frames and apply motion-coupled degradations
  \STATE Predict each frame independently: $\hat{\mathbf{m}}_{i,t}=f_\theta(\mathbf{x}_{i,t})$
  \STATE Compute $\mathcal{L}_{\mathrm{seg}}$ using Eq.~\eqref{eq:lseg}
  \STATE Warp previous predictions and compute $\mathcal{L}_{\mathrm{track}}$ using Eq.~\eqref{eq:ltrack}
  \STATE Update $\theta$ by minimising Eq.~\eqref{eq:total}
\ENDFOR
\end{algorithmic}
\end{algorithm}

%% file: section/Sec_IV_Experiments.tex
\section{Experiments}
\label{sec:experiments}

\subsection{Setup}
\label{sec:setup}
\paragraph{Datasets and protocol.}
All models are trained only on Kvasir-SEG~\cite{kvasir-dataset} and evaluated
zero-shot on ClinicDB~\cite{clinicdb-dataset}, ColonDB~\cite{colondb-dataset},
PolypGen~\cite{polypgen-dataset}, and ETIS-LaribPolypDB~\cite{etis-dataset}.
For Kvasir, ClinicDB, and ColonDB, we report both clean images and separately
generated blurred/degraded variants, denoted by C and B. The degraded evaluation
pipeline is image-wise and never used for training. It shares broad corruption
families with MEPVA, such as blur, compression, illumination changes, optical
distortion, and specular-like artifacts, but not the same trajectory-conditioned
episode generation. PolypGen and ETIS are used as real video-derived
out-of-domain benchmarks without synthetic test corruption.

\paragraph{Metrics and training cost.}
Clean denotes the mean over Kvasir-C, ClinicDB-C, and the ColonDB-C; Blur denotes
the mean over Kvasir-B, ClinicDB-B, and ColonDB-B; and Avg8 denotes the mean
over the six clean/degraded image-domain sets, PolypGen, and ETIS. Unless
otherwise specified, all scores are Dice coefficients. The Time column in
Table~\ref{tab:segformer_static_mepva} reports relative per-epoch training time,
normalized to Basic under the same hardware and batch-size setting. It measures
training overhead only; all methods use the same single-frame inference protocol.

\paragraph{Baselines and implementation.}
The primary comparison uses SegFormer-B0~\cite{segformer}.
We compare MEPVA against static augmentation baselines: Basic,
Cutout~\cite{cutout}, MixUp~\cite{mixup}, CutMix~\cite{cutmix},
AugMix~\cite{augmix}, ObjectAug~\cite{objectaug}, CopyPaste~\cite{copypaste},
KeepMix~\cite{keepmix}, and HSMix~\cite{hsmix}.
All models are trained for 200 epochs using AdamW with learning rate
$10^{-4}$, weight decay $5\times10^{-7}$, 20 epochs of linear warm-up,
and cosine annealing. Inputs are resized to 224$\times$224
before augmentation; for MEPVA, a lesion-centred local field-of-view crop
may be sampled and resized back to the input resolution. Spatial transforms
are applied identically to images and masks, while photometric degradations
are applied only to images. Each MEPVA episode uses $T=8$ frames, with
$\lambda_{\mathrm{trk}}=0.35$. For compute fairness, each optimisation step
uses the same number of training images: static baselines use 32 independently
augmented images, whereas MEPVA uses four pseudo-video episodes with eight
frames each. Model selection is performed only on the Kvasir-SEG validation
split; neither ETIS nor PolypGen is used for checkpoint or hyperparameter
selection. All experiments use a batch size of 16 on an NVIDIA A100 80G GPU,
and MEPVA adds training-time generation and tracking overhead without changing
the single-frame inference protocol. The full implementation details can be found on \href{https://github.com/your-repo}{GitHub}.

\begin{table*}[t]
\centering
\caption{
SegFormer-B0 comparison with static augmentation baselines.
MEPVA denotes the proposed motion-aware pseudo-video augmentation.
Kv, Cl, Co, and PG denote Kvasir, ClinicDB, ColonDB, and PolypGen-all, respectively.
C and B indicate clean and blurred test sets.
Clean is the mean over Kv-C, Cl-C, and Co-C; Blur is the mean over Kv-B, Cl-B, and Co-B. Avg8 denotes the eight-dataset average.
}
\label{tab:segformer_static_mepva}
\scriptsize
\setlength{\tabcolsep}{2.6pt}
\resizebox{\textwidth}{!}{%
\begin{tabular}{lcccccccccccc}
\toprule
Method & Kv-C & Kv-B & Cl-C & Cl-B & Co-C & Co-B & Clean & Blur & PG & ETIS & Avg8 & Time\\
\midrule
Basic        & \textbf{.910} & .772 & \textbf{.880} & .613 & .713 & .460 & .834 & .615 & .526 & .617 & .686 & 1.00$\times$\\
Cutout~\cite{cutout}       & .910 & .771 & .859 & .610 & .668 & .462 & .812 & .614 & .557 & .618 & .682 & 1.01$\times$\\
MixUp~\cite{mixup}        & .896 & .790 & .832 & .540 & .742 & .513 & .823 & .614 & .566 & .577 & .682 & 1.17$\times$\\
CutMix~\cite{cutmix}       & .903 & .752 & .873 & .607 & .589 & .386 & .788 & .582 & .604 & .588 & .663 & 1.14$\times$\\
AugMix~\cite{augmix}       & .904 & .776 & .879 & .656 & .681 & .526 & .822 & .653 & .568 & .643 & .704 & 1.03$\times$\\
ObjectAug~\cite{objectaug}    & .897 & .774 & .878 & .613 & .677 & .447 & .818 & .611 & .527 & .558 & .671 & 1.34$\times$\\
CopyPaste~\cite{copypaste}    & .901 & .745 & .858 & .579 & .600 & .348 & .786 & .557 & \textbf{.620} & .507 & .645 & 1.25$\times$\\
KeepMix~\cite{keepmix}      & .903 & .769 & .839 & .608 & .649 & .435 & .797 & .604 & .505 & .582 & .661 & 1.70$\times$\\
HSMix~\cite{hsmix}        & .901 & .771 & .872 & .593 & .631 & .420 & .801 & .595 & .543 & .605 & .667 & 1.22$\times$\\
Matched Static~\cite{endocaver}  & .896 & .823 & .830 & .698 & .689 & .502 & .805 & .680 & .528 & .665 & .706 & 1.11$\times$\\
\midrule
\textbf{MEPVA}
             & .907 & \textbf{.830} & .858 & \textbf{.708} & \textbf{.775} & \textbf{.622} & \textbf{.847} & \textbf{.720} & .560 & \textbf{.718} & \textbf{.747} & 1.35$\times$\\
\bottomrule
\end{tabular}%
}
\end{table*}

\begin{table}[t]
\centering
\caption{Multi-seed comparison on SegFormer-B0. Results are reported as mean $\pm$ standard deviation over three seeds (42, 43, and 44). Clean is the mean over Kvasir-C, ClinicDB-C, and ColonDB-C; Blur is the mean over Kvasir-B, ClinicDB-B, and ColonDB-B; Avg8 is the mean over the six clean/blurred image-domain test sets, PolypGen, and ETIS.}
\label{tab:multiseed_compact}
\resizebox{\textwidth}{!}{%
\begin{tabular}{lccccc}
\toprule
Method & Clean & Blur & PG & ETIS & Avg8 \\
\midrule
Basic
& $0.839 \pm 0.008$
& $0.630 \pm 0.019$
& $0.568 \pm 0.018$
& $0.684 \pm 0.027$
& $0.707 \pm 0.010$ \\

AugMix
& $0.822 \pm 0.006$
& $0.652 \pm 0.010$
& $0.568 \pm 0.013$
& $0.681 \pm 0.022$
& $0.709 \pm 0.004$ \\

CopyPaste
& $0.800 \pm 0.014$
& $0.608 \pm 0.012$
& $\mathbf{0.577 \pm 0.026}$
& $0.648 \pm 0.042$
& $0.681 \pm 0.006$ \\

\midrule
\textbf{MEPVA}
& $\mathbf{0.851 \pm 0.005}$
& $\mathbf{0.725 \pm 0.007}$
& $0.552 \pm 0.014$
& $\mathbf{0.696 \pm 0.020}$
& $\mathbf{0.747 \pm 0.003}$ \\
\bottomrule
\end{tabular}}
\end{table}
    
\subsection{Cross-Domain Generalization}
\label{sec:main_results}

Table~\ref{tab:segformer_static_mepva} compares MEPVA with static augmentation
baselines using SegFormer-B0.

\paragraph{Blurred/degraded robustness.}
MEPVA obtains the best score on every blurred column. Relative to the strongest
static baseline in each column, it improves Kvasir-B by $4.0$ points, ClinicDB-B
by $5.2$ points, and ColonDB-B by $9.6$ points. The Blur average increases from
$0.653$ with AugMix to $0.720$ with MEPVA. This supports the main claim that
pseudo-video training improves robustness to video-like degradation. Matched Static proved that static degradation is useful for achieving good performance with low training-time overhead.

\begin{figure}[t]
    \centering
    \includegraphics[width=0.9\linewidth]{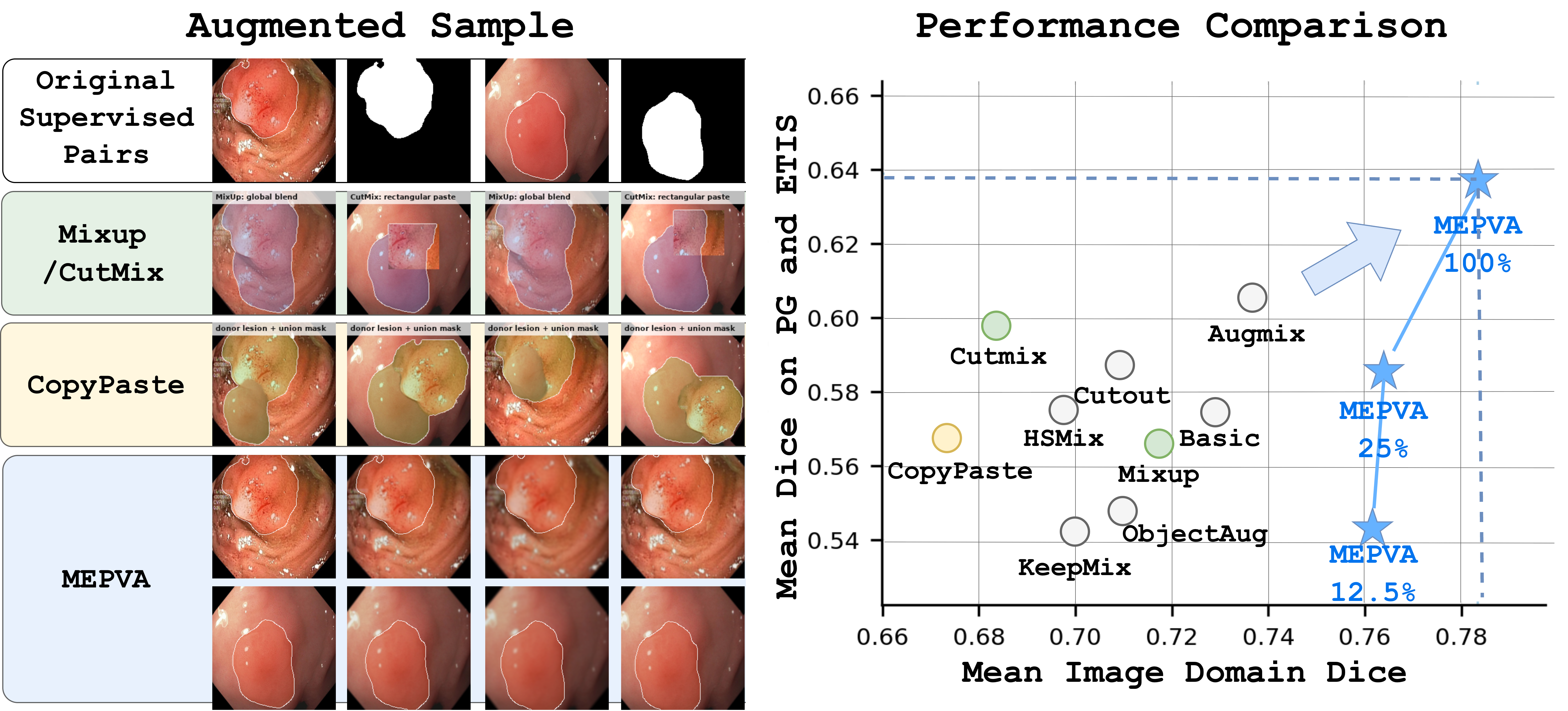}
    \caption{
    Static and pseudo-video augmentation lead to different robustness profiles.
    The figure contrasts context-oriented static mixing with MEPVA-style temporal
    augmentation across out-of-domain settings. Static mixing methods can remain
    competitive on PolypGen, where dataset shift is more related to object appearance,
    background composition, and annotation style. In contrast, MEPVA shifts the model
    toward stronger robustness under blurred/degraded evaluation and ETIS-style
    video-derived testing. This supports the interpretation that MEPVA is not a universal
    replacement for static augmentation, but a complementary temporal inductive bias
    whose benefit is most visible when the target shift is acquisition-like.
    }
    \label{fig:tradeoff}
\end{figure}

\paragraph{Out-of-domain behaviour.}
MEPVA also improves ETIS to $0.718$, outperforming AugMix by $7.5$ points and
Basic by $10.1$ points. However, it is not universally better: CopyPaste remains
stronger on PolypGen ($0.620$ vs. $0.560$). Figure~\ref{fig:tradeoff} summarizes
this static--temporal trade-off. Static mixing methods can better handle
context- or composition-driven shifts, whereas MEPVA shifts the robustness
profile toward degraded and video-derived settings.

\paragraph{Stability over seeds.}
Table~\ref{tab:multiseed_compact} repeats representative methods over three
seeds. MEPVA retains the best mean Clean, Blur, ETIS, and Avg8 scores, improving
Blur from $0.652\pm0.010$ with AugMix to $0.725\pm0.007$ and Avg8 from
$0.709\pm0.004$ to $0.747\pm0.003$. CopyPaste remains stronger on PolypGen,
consistent with the trade-off above.

\subsection{Cross-Architecture Transferability}
\label{sec:crossarch}

Table~\ref{tab:cross_backbone_complete} evaluates whether the gains are tied to
SegFormer-B0. MEPVA improves the Blur average over the best static augmentation
for all four backbones: $+9.9$ points for CFFormer, $+8.8$ for CMUNeXt-L, $+9.3$
for UNet, and $+6.7$ for SegFormer-B0. ETIS also improves across backbones,
with gains of $+4.9$, $+1.3$, $+2.5$, and $+7.5$ points, respectively. Thus,
the video-style robustness gain is not specific to a single architecture.

The clean-image and PolypGen trends are less uniform. For example, MEPVA does
not achieve the best UNet Clean score and underperforms the best static baseline
on PolypGen for every backbone. This again indicates that MEPVA mainly improves
degradation- and video-derived robustness, rather than all domain shifts.

\begin{table*}[!b]
\centering
\caption{
Cross-backbone comparison under the same train-on-Kvasir and zero-shot evaluation protocol. Rows are grouped by backbone, and columns report dataset-level Dice together with Clean, Blur, and Avg8 summaries. MEPVA improves Blur and ETIS across all four backbones, showing architecture-agnostic video-style robustness, while PolypGen remains more favorable to some static context-oriented augmentations.
}
\label{tab:cross_backbone_complete}
\scriptsize
\setlength{\tabcolsep}{2.5pt}
\resizebox{\textwidth}{!}{%
\begin{tabular}{llccccccccccc}
\toprule
Backbone & Aug. & Kv-C & Kv-B & Cl-C & Cl-B & Co-C & Co-B & Clean & Blur & PG & ETIS & Avg8 \\
\midrule
\multirow{6}{*}{CFFormer~\cite{cfformer}}
 & Basic  & .917 & .756 & .863 & .551 & .622 & .434 & .800 & .581 & .599 & .676 & .677 \\
 & Cutout & .912 & .776 & .856 & .617 & .649 & .442 & .806 & .612 & .608 & .685 & .693 \\
 & MixUp  & .911 & .777 & .861 & .591 & .628 & .473 & .800 & .614 & \textbf{.640} & .672 & .694 \\
 & KeepMix & .908 & .778 & .848 & .512 & .684 & .438 & .814 & .576 & .504 & .681 & .669 \\
 & HSMix  & .916 & .783 & .840 & .548 & .600 & .389 & .785 & .574 & .557 & .625 & .657 \\
 & \textbf{MEPVA} & .916 & \textbf{.834} & \textbf{.871} & \textbf{.724} & \textbf{.768} & \textbf{.582} & \textbf{.851} & \textbf{.713} & .557 & \textbf{.734} & \textbf{.748} \\
\midrule
\multirow{6}{*}{CMUNeXt-L~\cite{cmunext}}
 & Basic  & \textbf{.828} & .657 & .680 & .384 & .523 & .297 & .677 & .446 & .358 & .393 & .515 \\
 & Cutout & .824 & .653 & \textbf{.726} & .439 & .530 & .286 & .693 & .459 & \textbf{.399} & .364 & .528 \\
 & MixUp  & .795 & .669 & .569 & .372 & .626 & .392 & .663 & .477 & .345 & .328 & .512 \\
 & KeepMix & .780 & .634 & .647 & .411 & .433 & .293 & .620 & .446 & .251 & .337 & .473 \\
 & HSMix  & .821 & .665 & .616 & .375 & .540 & .297 & .659 & .445 & .319 & .337 & .496 \\
 & \textbf{MEPVA} & .803 & \textbf{.723} & .717 & \textbf{.559} & \textbf{.677} & \textbf{.413} & \textbf{.732} & \textbf{.565} & .339 & \textbf{.406} & \textbf{.579} \\
\midrule
\multirow{6}{*}{UNet~\cite{2015unet}}
 & Basic  & \textbf{.870} & .676 & .703 & .384 & .509 & .274 & .694 & .444 & \textbf{.479} & .423 & .539 \\
 & Cutout & .869 & .690 & \textbf{.763} & .440 & .594 & .306 & \textbf{.742} & .478 & .472 & .391 & .565 \\
 & MixUp  & .847 & .705 & .741 & .445 & .529 & .284 & .706 & .478 & .460 & .452 & .558 \\
 & KeepMix & .859 & .697 & .659 & .374 & .488 & .262 & .669 & .444 & .351 & .448 & .517 \\
 & HSMix  & .862 & .684 & .645 & .421 & \textbf{.611} & .284 & .706 & .463 & .472 & .423 & .550 \\
 & \textbf{MEPVA} & .834 & \textbf{.733} & .708 & \textbf{.547} & .588 & \textbf{.433} & .710 & \textbf{.571} & .384 & \textbf{.477} & \textbf{.588} \\
\midrule
\multirow{6}{*}{SegFormer-B0~\cite{segformer}}
 & Basic  & \textbf{.910} & .772 & \textbf{.880} & .613 & .713 & .460 & .834 & .615 & .526 & .617 & .686 \\
 & Cutout & .905 & .787 & .875 & .649 & .671 & .434 & .817 & .624 & .547 & .636 & .688 \\
 & MixUp  & .896 & .790 & .832 & .540 & .742 & .513 & .823 & .614 & \textbf{.566} & .577 & .682 \\
 & KeepMix & .903 & .769 & .839 & .608 & .649 & .435 & .797 & .604 & .505 & .582 & .661 \\
 & HSMix  & .901 & .771 & .872 & .593 & .631 & .420 & .801 & .595 & .543 & .605 & .667 \\
 & \textbf{MEPVA} & .907 & \textbf{.830} & .858 & \textbf{.708} & \textbf{.775} & \textbf{.622} & \textbf{.847} & \textbf{.720} & .560 & \textbf{.718} & \textbf{.747} \\
\bottomrule
\end{tabular}%
}
\vspace{1mm}

\includegraphics[width=1.0\textwidth]{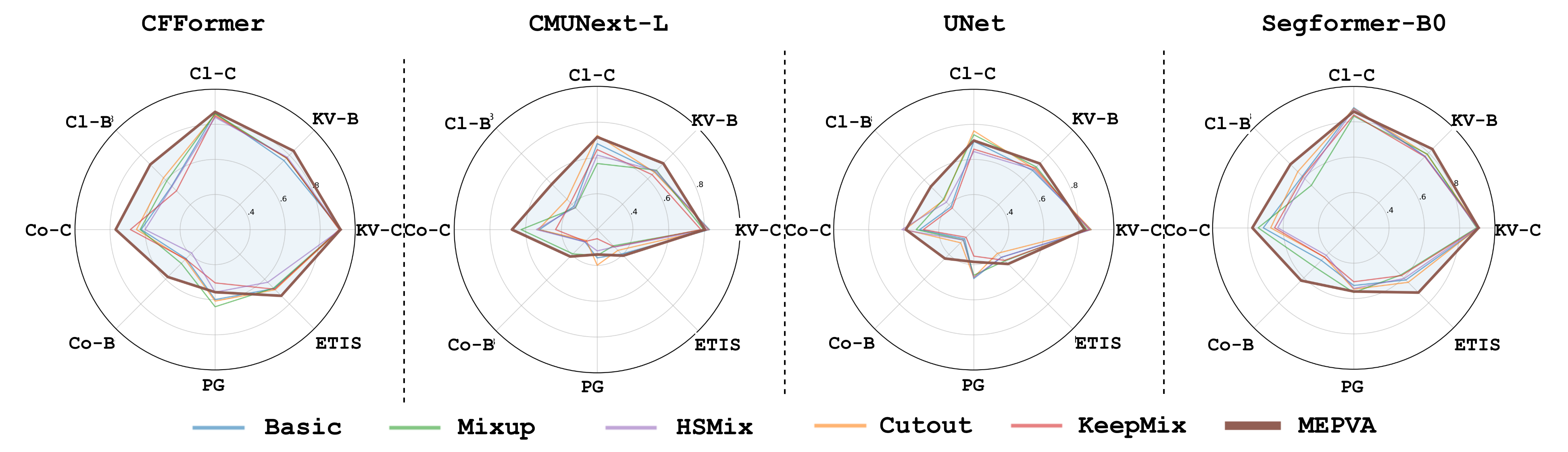}

\vspace{-2mm}
\end{table*}

\subsection{Potential of Data Efficiency}

\label{sec:dataeff}

Table~\ref{tab:data_efficiency_complete} compares MEPVA with MixUp and CopyPaste using $5\%$, $12.5\%$, and $25\%$ of the Kvasir-SEG training split. MEPVA is strongest in low-data regimes: with only $12.5\%$ training data, it obtains Avg8 $0.705$, exceeding full-data MixUp ($0.682$) and CopyPaste ($0.645$). Its Blur score also reaches $0.697$, compared with $0.566$ for MixUp and $0.488$ for CopyPaste at the same data ratio. This suggests that pseudo-video episodes provide useful additional supervision per annotated image.

This result should be interpreted as evidence of data efficiency against representative static baselines, not as a complete annotation-efficiency study.

\begin{table*}[!t]
\centering
\caption{
Data-efficiency comparison against representative static augmentation baselines.
We report reduced-data and full-data settings for MEPVA, MixUp, and CopyPaste.
Clean is the mean over Kv-C, Cl-C, and Co-C; Blur is the mean over Kv-B, Cl-B, and Co-B.
Avg8 is computed over the same eight test sets as in Table~\ref{tab:cross_backbone_complete}.
}
\label{tab:data_efficiency_complete}
\scriptsize
\resizebox{\textwidth}{!}{%
\begin{tabular}{llccccccccccc}
\toprule
Method & Data & Kv-C & Kv-B & Cl-C & Cl-B & Co-C & Co-B & Clean & Blur & PG & ETIS & Avg8 \\
\midrule
\textbf{MEPVA} & 5\%
& \textbf{.847} & \textbf{.746} & .794 & \textbf{.641} & .625 & \textbf{.543}
& .755 & \textbf{.643} & \textbf{.449} & \textbf{.507} & \textbf{.644} \\
\textbf{MEPVA} & 12.5\%
& \textbf{.877} & \textbf{.796} & \textbf{.849} & \textbf{.718} & \textbf{.746} & \textbf{.576}
& \textbf{.824} & \textbf{.697} & .498 & \textbf{.583} & \textbf{.705} \\
\textbf{MEPVA} & 25\%
& \textbf{.893} & \textbf{.795} & \textbf{.847} & \textbf{.719} & .688 & \textbf{.631}
& \textbf{.810} & \textbf{.715} & \textbf{.524} & \textbf{.639} & \textbf{.717} \\
\textbf{MEPVA} & 100\%
& \textbf{.907} & \textbf{.830} & .858 & \textbf{.708} & \textbf{.775} & \textbf{.622}
& \textbf{.847} & \textbf{.720} & .560 & \textbf{.718} & \textbf{.747} \\
\midrule
MixUp~\cite{mixup} & 5\%
& .791 & .649 & .713 & .528 & .463 & .385
& .656 & .521 & \textbf{.449} & .436 & .552 \\
MixUp~\cite{mixup} & 12.5\%
& .830 & .725 & .789 & .580 & .565 & .393
& .728 & .566 & .491 & .481 & .607 \\
MixUp~\cite{mixup} & 25\%
& .877 & .760 & .812 & .585 & \textbf{.718} & .593
& .802 & .646 & .519 & .599 & .683 \\
MixUp & 100\%
& .896 & .790 & .832 & .540 & .742 & .513
& .823 & .614 & \textbf{.566} & .577 & .682 \\
\midrule
CopyPaste~\cite{copypaste} & 5\%
& .805 & .624 & .777 & .533 & .507 & .351
& .697 & .503 & .440 & .464 & .563 \\
CopyPaste~\cite{copypaste} & 12.5\%
& .841 & .687 & .823 & .535 & .508 & .242
& .724 & .488 & \textbf{.500} & .475 & .577 \\
CopyPaste~\cite{copypaste} & 25\%
& .874 & .685 & .846 & .523 & .594 & .277
& .771 & .495 & .514 & .554 & .608 \\
CopyPaste & 100\%
& .901 & .745 & \textbf{.858} & .579 & .600 & .348
& .786 & .557 & \textbf{.620} & .507 & .645 \\
\bottomrule
\end{tabular}%
}
\vspace{1mm}
\includegraphics[width=1.0\textwidth]{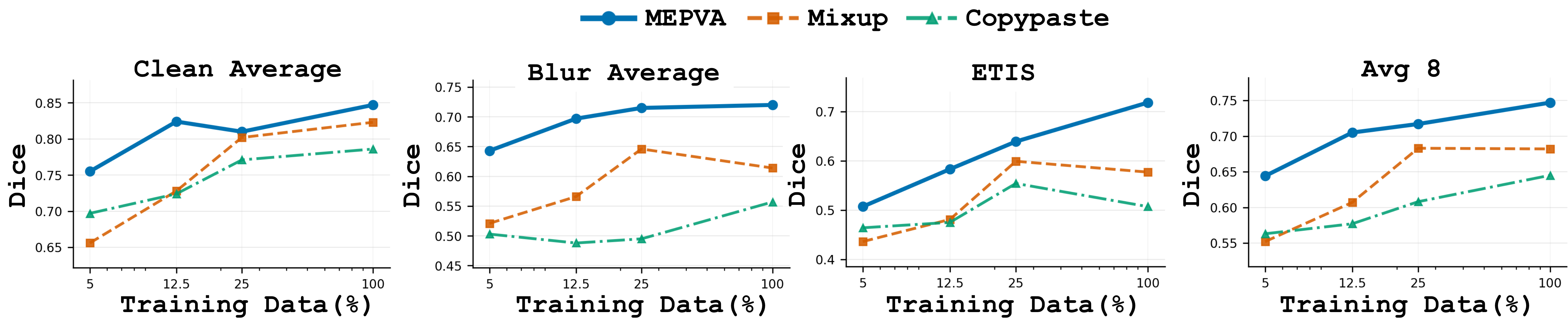}
\vspace{-2mm}
\end{table*}

\subsection{Ablation Studies}
\label{sec:ablation}
Table~\ref{tab:mepva_ablation} isolates the effects of episode length, tracking weight, and motion source. The full setting uses $T{=}8$ and $\lambda_{\mathrm{trk}}{=}0.35$.

\paragraph{Static degradation versus pseudo-video structure.} The matched static degradation baseline applies blur, compression, illumination, optical distortion, and specular-like corruption independently to each training image. It reaches Blur $0.680$ and Avg8 $0.706$, as shown in Table~\ref{tab:segformer_static_mepva}, confirming that degradation exposure is already a strong robustness signal.

\paragraph{Known-motion tracking.} Adding known-motion tracking further improves ETIS from $0.680$ to $0.718$, while only slightly changing Avg8 ($0.745$ to $0.747$) and PG ($0.564$ to $0.560$). Thus, tracking is not the dominant source of average robustness; it provides a targeted benefit for video-derived generalization. Stronger tracking weights reduce ETIS and hurt PG, suggesting that motion equivariance should regularize segmentation rather than dominate it.

\paragraph{Episode length and motion source.} Increasing the episode length from $T{=}4$ to $T{=}8$ improves ETIS from $0.689$ to $0.718$. Replacing generator-provided displacement with a learned motion head reduces ETIS to $0.668$ at $T{=}8$, despite comparable Clean performance. This supports using the known displacement from the pseudo-video generator rather than jointly learning motion estimation.

\begin{table*}[!t]
\centering
\caption{
Question-oriented ablation of MEPVA. 
The full setting is \textbf{Default MEPVA} with $T{=}8$ and
$\lambda_{\mathrm{trk}}{=}0.35$. 
$\Delta$ETIS and $\Delta$PG are computed relative to the full setting.
The ablation shows that known-motion tracking mainly benefits video-derived
generalization, while PolypGen reflects a different context-oriented shift.
}
\label{tab:mepva_ablation}
\scriptsize
\setlength{\tabcolsep}{4.0pt}
\resizebox{\textwidth}{!}{%
\begin{tabular}{llccccccc}
\toprule
Question & Configuration & Clean & Blur & PG & ETIS & Avg8 & $\Delta$ETIS & $\Delta$PG \\
\midrule
\multirow{1}{*}{Episode length}
& Shorter episode $(T{=}4,\lambda_{\rm trk}{=}.35)$
& .841 & \textbf{.732} & .535 & .689 & .743 & $-2.9$ & $-2.5$ \\
\midrule
\multirow{4}{*}{Tracking weight}
& W/o tracking $(T{=}8,\lambda_{\rm trk}{=}0)$
& .848 & .725 & .564 & .680 & .745 & $-3.8$ & $+0.4$ \\
& Weak tracking $(T{=}8,\lambda_{\rm trk}{=}.10)$
& .835 & .731 & .558 & .663 & .740 & $-5.5$ & $-0.3$ \\
& Strong tracking $(T{=}8,\lambda_{\rm trk}{=}.70)$
& .842 & .728 & .513 & .666 & .736 & $-5.2$ & $-4.7$ \\
& Very strong tracking $(T{=}8,\lambda_{\rm trk}{=}1.00)$
& .835 & .730 & .529 & .663 & .735 & $-5.5$ & $-3.1$ \\
\midrule
\multirow{2}{*}{Motion source}
& Learned motion head $(T{=}4,\lambda_{\rm trk}{=}.35)$
& .838 & .697 & .537 & .686 & .729 & $-3.2$ & $-2.3$ \\
& Learned motion head $(T{=}8,\lambda_{\rm trk}{=}.35)$
& .849 & .709 & .542 & .668 & .736 & $-5.0$ & $-1.8$ \\
\midrule
& \textbf{Default MEPVA} $(T{=}8,\lambda_{\rm trk}{=}.35)$
& \textbf{.847} & .720 & .560 & \textbf{.718} & \textbf{.747} & -- & -- \\
\bottomrule
\end{tabular}%
}

\end{table*}

%% file: section/Sec_V_Discussion.tex
\section{Discussion and Limitations}
\label{sec:discussion_limitations}

\noindent\textbf{Training cost and deployment.}\
Since the pseudo-video generator is used only for constructing training mini-batches, its cost does not affect deployment. We therefore restrict the computational claim to inference-time behaviour: MEPVA introduces no test-time architectural overhead, with additional computation confined to episode generation and tracking-loss computation during training. In our SegFormer-B0 implementation, MEPVA increases relative per-epoch training time to $1.35\times$ Basic augmentation, comparable to or lower than stronger static augmentation baselines such as ObjectAug and KeepMix.

\paragraph{Overlap and boundary robustness.}\
Beyond Dice, MEPVA improves boundary-sensitive segmentation on ETIS. Compared with matched static degradation, it improves IoU from $0.545$ to $0.604$ and reduces normalized HD95 from $0.280$ to $0.142$, indicating more accurate boundary localization under acquisition degradation. Recall also improves from $0.466$ to $0.496$. Interestingly, stronger motion can decrease Dice while further reducing normalized HD95, revealing an overlap--boundary trade-off and suggesting that motion strength should be calibrated to the target acquisition regime. Due to page limits, the full table is on \href{https://github.com/ReaganWu/MEPVA}{GitHub}.

\noindent\textbf{When is MEPVA useful?}\
MEPVA is most beneficial when the target distribution contains video-like acquisition artifacts, such as motion blur, local viewpoint displacement, unstable framing, and degraded boundary visibility. This explains its gains on blurred cross-domain sets and ETIS. In contrast, static copy-paste or mixing may remain competitive when the dominant shift concerns object appearance, background composition, or dataset-specific annotation style. MEPVA should therefore be viewed as a temporal inductive bias for robustness, rather than a universal replacement for static augmentation.

\noindent\textbf{Limitations.}\
MEPVA relies on synthetic pseudo-video episodes generated from still image--mask pairs and does not fully model real colonoscopy dynamics, including non-rigid tissue deformation, specular highlights, fluid motion, rapid camera rotation, or instrument occlusion. Moreover, the current formulation uses a dominant translation cue rather than dense optical flow, making it simple and architecture-agnostic but limiting complex frame-to-frame correspondence. Finally, the PolypGen trade-off suggests that motion-aware augmentation should be combined with complementary static augmentations when appearance-level distribution shift dominates.

\vspace{-3mm}

%% file: section/Sec_VI_Conclusion.tex
\section{Conclusion}
\label{sec:conclusion}

We presented MEPVA, a motion-equivariant pseudo-video augmentation strategy for improving the robustness of still-image polyp segmentation models. By converting static image--mask pairs into short pseudo-video episodes with known displacement cues, MEPVA provides supervised mask-tracking signals during training while preserving single-frame inference at test time. Experiments across clean, blurred, cross-domain, cross-backbone, and reduced-data settings show that MEPVA improves robustness to video-style degradation and transfers across different segmentation architectures. The results also reveal a clear static--temporal augmentation trade-off, indicating that MEPVA is best viewed as a complementary temporal inductive bias rather than a universal substitute for all static augmentation.

%% file: bmvc_final.bbl
\begin{thebibliography}{31}
\providecommand{\natexlab}[1]{#1}
\providecommand{\url}[1]{\texttt{#1}}
\expandafter\ifx\csname urlstyle\endcsname\relax
  \providecommand{\doi}[1]{doi: #1}\else
  \providecommand{\doi}{doi: \begingroup \urlstyle{rm}\Url}\fi

\bibitem[Ali et~al.(2023)Ali, Jha, Ghatwary, Realdon, Cannizzaro, Salem, Lamarque, Daul, Riegler, Anonsen, et~al.]{polypgen-dataset}
Sharib Ali, Debesh Jha, Noha Ghatwary, Stefano Realdon, Renato Cannizzaro, Osama~E Salem, Dominique Lamarque, Christian Daul, Michael~A Riegler, Kim~V Anonsen, et~al.
\newblock A multi-centre polyp detection and segmentation dataset for generalisability assessment.
\newblock \emph{Scientific Data}, 10\penalty0 (1):\penalty0 75, 2023.

\bibitem[Bernal et~al.(2012)Bernal, S{\'a}nchez, and Vilarino]{colondb-dataset}
Jorge Bernal, Javier S{\'a}nchez, and Fernando Vilarino.
\newblock Towards automatic polyp detection with a polyp appearance model.
\newblock \emph{Pattern Recognition}, 45\penalty0 (9):\penalty0 3166--3182, 2012.

\bibitem[Bernal et~al.(2015)Bernal, S{\'a}nchez, Fern{\'a}ndez-Esparrach, Gil, Rodr{\'\i}guez, and Vilari{\~n}o]{clinicdb-dataset}
Jorge Bernal, F~Javier S{\'a}nchez, Gloria Fern{\'a}ndez-Esparrach, Debora Gil, Cristina Rodr{\'\i}guez, and Fernando Vilari{\~n}o.
\newblock Wm-dova maps for accurate polyp highlighting in colonoscopy: Validation vs. saliency maps from physicians.
\newblock \emph{Computerized medical imaging and graphics}, 43:\penalty0 99--111, 2015.

\bibitem[Cheng et~al.(2021)Cheng, Tai, and Tang]{stcn}
Ho~Kei Cheng, Yu-Wing Tai, and Chi-Keung Tang.
\newblock Rethinking space-time networks with improved memory coverage for efficient video object segmentation.
\newblock \emph{Advances in neural information processing systems}, 34:\penalty0 11781--11794, 2021.

\bibitem[Cohen and Welling(2016)]{gcnn}
Taco Cohen and Max Welling.
\newblock Group equivariant convolutional networks.
\newblock In \emph{International conference on machine learning}, pages 2990--2999. PMLR, 2016.

\bibitem[DeVries and Taylor(2017)]{cutout}
Terrance DeVries and Graham~W Taylor.
\newblock Improved regularization of convolutional neural networks with cutout.
\newblock \emph{arXiv preprint arXiv:1708.04552}, 2017.

\bibitem[Fan et~al.(2020)Fan, Ji, Zhou, Chen, Fu, Shen, and Shao]{fan2020pranet}
Deng-Ping Fan, Ge-Peng Ji, Tao Zhou, Geng Chen, Huazhu Fu, Jianbing Shen, and Ling Shao.
\newblock Pranet: Parallel reverse attention network for polyp segmentation.
\newblock In \emph{International conference on medical image computing and computer-assisted intervention}, pages 263--273. Springer, 2020.

\bibitem[Ghiasi et~al.(2021)Ghiasi, Cui, Srinivas, Qian, Lin, Cubuk, Le, and Zoph]{copypaste}
Golnaz Ghiasi, Yin Cui, Aravind Srinivas, Rui Qian, Tsung-Yi Lin, Ekin~D Cubuk, Quoc~V Le, and Barret Zoph.
\newblock Simple copy-paste is a strong data augmentation method for instance segmentation.
\newblock In \emph{Proceedings of the IEEE/CVF conference on computer vision and pattern recognition}, pages 2918--2928, 2021.

\bibitem[Hendrycks et~al.(2019)Hendrycks, Mu, Cubuk, Zoph, Gilmer, and Lakshminarayanan]{augmix}
Dan Hendrycks, Norman Mu, Ekin~D Cubuk, Barret Zoph, Justin Gilmer, and Balaji Lakshminarayanan.
\newblock Augmix: A simple data processing method to improve robustness and uncertainty.
\newblock \emph{arXiv preprint arXiv:1912.02781}, 2019.

\bibitem[Jaderberg et~al.(2015)Jaderberg, Simonyan, Zisserman, et~al.]{spatial-transformer}
Max Jaderberg, Karen Simonyan, Andrew Zisserman, et~al.
\newblock Spatial transformer networks.
\newblock \emph{Advances in neural information processing systems}, 28, 2015.

\bibitem[Jain et~al.(2019)Jain, Wang, and Gonzalez]{accel}
Samvit Jain, Xin Wang, and Joseph~E Gonzalez.
\newblock Accel: A corrective fusion network for efficient semantic segmentation on video.
\newblock In \emph{Proceedings of the IEEE/CVF conference on computer vision and pattern recognition}, pages 8866--8875, 2019.

\bibitem[Li et~al.(2026)Li, Xu, He, Liu, Zhang, Wang, Qu, and Qiu]{cfformer}
Jiaxuan Li, Qing Xu, Xiangjian He, Ziyu Liu, Daokun Zhang, Ruili Wang, Rong Qu, and Guoping Qiu.
\newblock Cfformer: Cross cnn-transformer channel attention and spatial feature fusion for improved segmentation of heterogeneous medical images.
\newblock \emph{Expert Systems with Applications}, 295:\penalty0 128835, 2026.

\bibitem[Liu et~al.(2023)Liu, Ono, and Bise]{keepmix}
Xiaoqing Liu, Kenji Ono, and Ryoma Bise.
\newblock Mixing data augmentation with preserving foreground regions in medical image segmentation.
\newblock In \emph{2023 IEEE 20th International Symposium on Biomedical Imaging (ISBI)}, pages 1--5. IEEE, 2023.

\bibitem[Oh et~al.(2019)Oh, Lee, Xu, and Kim]{stm}
Seoung~Wug Oh, Joon-Young Lee, Ning Xu, and Seon~Joo Kim.
\newblock Video object segmentation using space-time memory networks.
\newblock In \emph{Proceedings of the IEEE/CVF international conference on computer vision}, pages 9226--9235, 2019.

\bibitem[Pogorelov et~al.(2017)Pogorelov, Randel, Griwodz, Eskeland, de~Lange, Johansen, Spampinato, Dang-Nguyen, Lux, Schmidt, et~al.]{kvasir-dataset}
Konstantin Pogorelov, Kristin~Ranheim Randel, Carsten Griwodz, Sigrun~Losada Eskeland, Thomas de~Lange, Dag Johansen, Concetto Spampinato, Duc-Tien Dang-Nguyen, Mathias Lux, Peter~Thelin Schmidt, et~al.
\newblock Kvasir: A multi-class image dataset for computer aided gastrointestinal disease detection.
\newblock In \emph{Proceedings of the 8th ACM on Multimedia Systems Conference}, pages 164--169, 2017.

\bibitem[Ronneberger et~al.(2015)Ronneberger, Fischer, and Brox]{2015unet}
Olaf Ronneberger, Philipp Fischer, and Thomas Brox.
\newblock U-net: Convolutional networks for biomedical image segmentation.
\newblock In \emph{International Conference on Medical image computing and computer-assisted intervention}, pages 234--241. Springer, 2015.

\bibitem[Silva et~al.(2014)Silva, Histace, Romain, Dray, and Granado]{etis-dataset}
Juan Silva, Aymeric Histace, Olivier Romain, Xavier Dray, and Bertrand Granado.
\newblock Toward embedded detection of polyps in wce images for early diagnosis of colorectal cancer.
\newblock \emph{International journal of computer assisted radiology and surgery}, 9\penalty0 (2):\penalty0 283--293, 2014.

\bibitem[Sun et~al.(2025)Sun, Dornaika, and Barrena]{hsmix}
Danyang Sun, Fadi Dornaika, and Nagore Barrena.
\newblock Hsmix: Hard and soft mixing data augmentation for medical image segmentation.
\newblock \emph{Information Fusion}, 115:\penalty0 102741, 2025.

\bibitem[Sun et~al.(2018)Sun, Yang, Liu, and Kautz]{pwcnet}
Deqing Sun, Xiaodong Yang, Ming-Yu Liu, and Jan Kautz.
\newblock Pwc-net: Cnns for optical flow using pyramid, warping, and cost volume.
\newblock In \emph{Proceedings of the IEEE conference on computer vision and pattern recognition}, pages 8934--8943, 2018.

\bibitem[Tang et~al.(2024)Tang, Ding, Quan, Wang, Ning, and Zhou]{cmunext}
Fenghe Tang, Jianrui Ding, Quan Quan, Lingtao Wang, Chunping Ning, and S~Kevin Zhou.
\newblock Cmunext: An efficient medical image segmentation network based on large kernel and skip fusion.
\newblock In \emph{2024 IEEE International Symposium on Biomedical Imaging (ISBI)}, pages 1--5. IEEE, 2024.

\bibitem[Teed and Deng(2020)]{raft}
Zachary Teed and Jia Deng.
\newblock Raft: Recurrent all-pairs field transforms for optical flow.
\newblock In \emph{European conference on computer vision}, pages 402--419. Springer, 2020.

\bibitem[Wang et~al.(2019)Wang, Jabri, and Efros]{cycletime}
Xiaolong Wang, Allan Jabri, and Alexei~A Efros.
\newblock Learning correspondence from the cycle-consistency of time.
\newblock In \emph{Proceedings of the IEEE/CVF conference on computer vision and pattern recognition}, pages 2566--2576, 2019.

\bibitem[Wei et~al.(2021)Wei, Hu, Zhang, Li, Zhou, and Cui]{wei2021shallow}
Jun Wei, Yiwen Hu, Ruimao Zhang, Zhen Li, S~Kevin Zhou, and Shuguang Cui.
\newblock Shallow attention network for polyp segmentation.
\newblock In \emph{International conference on medical image computing and computer-assisted intervention}, pages 699--708. Springer, 2021.

\bibitem[Wu et~al.(2026)Wu, Ou, Tan, Yang, Fang, Wang, and Phan]{endocaver}
Zhuoyu Wu, Wenhui Ou, Pei-Sze Tan, Jiayan Yang, Wenqi Fang, Zheng Wang, and Raphaël C.-W. Phan.
\newblock Endocaver: Handling fog, blur and glare in endoscopic images via joint deblurring-segmentation.
\newblock In \emph{ICASSP 2026 - 2026 IEEE International Conference on Acoustics, Speech and Signal Processing (ICASSP)}, pages 6981--6985, 2026.
\newblock \doi{10.1109/ICASSP55912.2026.11461918}.

\bibitem[Xie et~al.(2021)Xie, Wang, Yu, Anandkumar, Alvarez, and Luo]{segformer}
Enze Xie, Wenhai Wang, Zhiding Yu, Anima Anandkumar, Jose~M Alvarez, and Ping Luo.
\newblock Segformer: Simple and efficient design for semantic segmentation with transformers.
\newblock \emph{Advances in neural information processing systems}, 34:\penalty0 12077--12090, 2021.

\bibitem[Yun et~al.(2019)Yun, Han, Oh, Chun, Choe, and Yoo]{cutmix}
Sangdoo Yun, Dongyoon Han, Seong~Joon Oh, Sanghyuk Chun, Junsuk Choe, and Youngjoon Yoo.
\newblock Cutmix: Regularization strategy to train strong classifiers with localizable features.
\newblock In \emph{Proceedings of the IEEE/CVF international conference on computer vision}, pages 6023--6032, 2019.

\bibitem[Zhang et~al.(2017)Zhang, Cisse, Dauphin, and Lopez-Paz]{mixup}
Hongyi Zhang, Moustapha Cisse, Yann~N Dauphin, and David Lopez-Paz.
\newblock mixup: Beyond empirical risk minimization.
\newblock \emph{arXiv preprint arXiv:1710.09412}, 2017.

\bibitem[Zhang et~al.(2021{\natexlab{a}})Zhang, Zhang, and Xu]{objectaug}
Jiawei Zhang, Yanchun Zhang, and Xiaowei Xu.
\newblock Objectaug: object-level data augmentation for semantic image segmentation.
\newblock In \emph{2021 international joint conference on neural networks (IJCNN)}, pages 1--8. IEEE, 2021{\natexlab{a}}.

\bibitem[Zhang et~al.(2020)Zhang, Li, Li, Cui, Qian, and Yu]{zhang2020adaptive}
Ruifei Zhang, Guanbin Li, Zhen Li, Shuguang Cui, Dahong Qian, and Yizhou Yu.
\newblock Adaptive context selection for polyp segmentation.
\newblock In \emph{International conference on medical image computing and computer-assisted intervention}, pages 253--262. Springer, 2020.

\bibitem[Zhang et~al.(2021{\natexlab{b}})Zhang, Liu, and Hu]{zhang2021transfuse}
Yundong Zhang, Huiye Liu, and Qiang Hu.
\newblock Transfuse: Fusing transformers and cnns for medical image segmentation.
\newblock In \emph{International conference on medical image computing and computer-assisted intervention}, pages 14--24. Springer, 2021{\natexlab{b}}.

\bibitem[Zhu et~al.(2017)Zhu, Xiong, Dai, Yuan, and Wei]{deepfeatureflow}
Xizhou Zhu, Yuwen Xiong, Jifeng Dai, Lu~Yuan, and Yichen Wei.
\newblock Deep feature flow for video recognition.
\newblock In \emph{Proceedings of the IEEE conference on computer vision and pattern recognition}, pages 2349--2358, 2017.

\end{thebibliography}
